\documentclass[11pt]{article}
\usepackage[margin=1in]{geometry}
\usepackage[T1]{fontenc}
\usepackage{mathptmx}
\usepackage{graphicx}
\usepackage{xspace}

\usepackage{amsmath,amssymb}
\usepackage{booktabs}
\usepackage{array}
\usepackage{longtable}
\usepackage{multirow}
\usepackage{makecell}
\usepackage{xcolor}
\usepackage{url}
\usepackage{siunitx}
\usepackage{enumitem}

\newcolumntype{R}[1]{>{\raggedleft\arraybackslash}p{#1}}
\newcolumntype{L}[1]{>{\raggedright\arraybackslash}p{#1}}
\newcolumntype{C}[1]{>{\centering\arraybackslash}p{#1}}

\newcommand{\um}{UrbanMOT\xspace}

\usepackage[numbers,sort&compress]{natbib}
\usepackage[section]{placeins}
\usepackage{float}

\definecolor{linkblue}{rgb}{0.21,0.49,0.74}
\usepackage[breaklinks,colorlinks,allcolors=linkblue]{hyperref}
\usepackage[capitalize]{cleveref}
\newcommand{\eg}{e.g.\@\xspace}

\title{\um: A Multi-Object Tracking Benchmark in Severely Occluded Multi-Class Environments}
\author{Aulia Rahman \qquad Daisuke Fukuda\\
Department of Civil Engineering, The University of Tokyo\\
\texttt{\{aulia-r@g.ecc, fukuda@civil.t\}.u-tokyo.ac.jp}}
\date{}

\begin{document}
\maketitle

\begin{abstract}
Heterogeneous urban traffic violates two main assumptions underlying
multi-object tracking: a single object class, and
largely uninterrupted object visibility. Existing benchmarks do not
capture this setting: pedestrian and sports datasets emphasize visually
similar identities, autonomous-driving datasets use moving platforms
and rarely distinguish motorcycles, and the closest fixed-camera
benchmark provides sparse key-frame annotations. We introduce \um: 601
ten-second clips from 32 Jakarta sites, containing 145{,}192 frames,
4.05 million bounding boxes, and 32{,}935 tracks across nine classes.
Motorcycles account for 58.7\% of boxes; each box includes occlusion and
truncation attributes; and a site-disjoint split prevents scene leakage.
Its motion is smoother and more lane-ordered than in existing MOT
benchmarks. Among eight trackers sharing one
detector, TrackTrack leads (HOTA 53.83). The anonymized clips, annotations, and code will be released under CC BY 4.0.
\end{abstract}

\begin{figure}[!h]\centering
\includegraphics[width=\linewidth]{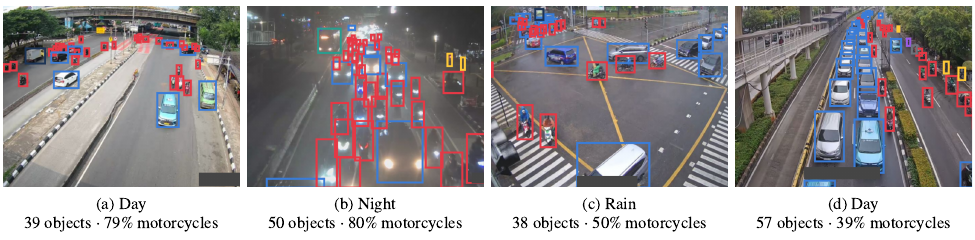}
\caption{\textbf{\um\ overview.} Annotated frames from four of the 32 CCTV
sites in Jakarta, under day, night, and rain. Each panel gives the
condition, the number of annotated objects, and the share of motorcycles.
Camera text overlays are masked.}
\label{fig:overview}
\end{figure}

\section{Introduction}
\label{sec:intro}

In multi-object tracking by detection, detections are associated across
frames using both motion and appearance cues. However, when occlusion
hides an object for several frames, motion alone cannot bridge the gap,
and appearance becomes the main cue for association. Studying this requires
per-box occlusion labels on dense, multi-class traffic, which existing
benchmarks do not provide.

\um\ is a benchmark for multi-object tracking under severe occlusion and
across multiple classes. It contains 601 clips of 10\,s from 32 CCTV
sites in Jakarta (\cref{fig:overview}), with 4.05 million boxes in nine classes
(\cref{tab:stats}). Motorcycles are 58.7\% of those boxes, alongside
cars, buses, trucks, three-wheelers, and pedestrians. Occlusion is
frequent and severe: 36.7\% of validation boxes have more than 40\% of
their area covered by other objects (\cref{sec:dataset}). The split is
site-disjoint, with 26 training sites and six validation sites, which
prevents scene leakage and tests cross-site generalization.

In existing MOT benchmarks, association is hard because motion is
irregular (DanceTrack~\cite{sun2022dancetrack},
SportsMOT~\cite{sportsmot}) or crowds are dense
(MOT17~\cite{dendorfer2021motchallenge}, MOT20~\cite{mot20}). In \um,
motion is smooth and lane order rarely changes, so association is nearly
solved when every box is present (\cref{fig:difficulty}).

\paragraph{Contribution.}
We release \um, a benchmark for multi-object tracking on heterogeneous
classes under severe occlusion, with a site-disjoint evaluation protocol,
a detection baseline, and an eight-tracker benchmark
(\cref{sec:detection,sec:trackers}).

\noindent\cref{sec:related} situates \um\ among MOT benchmarks and
occluded-ReID work; \cref{sec:dataset,sec:eval,sec:trackers} present the
dataset and baselines.

\section{Related Work}
\label{sec:related}

\paragraph{MOT benchmarks and appearance challenge.}
MOT17/20~\cite{dendorfer2021motchallenge,mot20} are established pedestrian-tracking
benchmarks evaluated with metrics such as
MOTA~\cite{bernardin2008clear} and HOTA~\cite{luiten2021hota}.
DanceTrack characterizes these benchmarks as having distinguishable
appearance and regular or approximately linear
motion~\cite{sun2022dancetrack}. Two recent benchmarks directly stress
the appearance cue.
DanceTrack~\cite{sun2022dancetrack} pairs uniform-costume dancers with
complex motion, so appearance cannot separate identities.
SportsMOT~\cite{sportsmot} features same-jersey players and fast,
complex motion. \um\ adds per-box occlusion labels in heterogeneous
traffic, where vehicles of many sizes occlude one another. On the traffic
side,
autonomous-driving
datasets~\cite{kitti,bdd100k,waymo,argoverse} are captured from moving
platforms and mostly feature sedans and trucks. VisDrone~\cite{visdrone}
is captured from drones and underrepresents motorcycle-dense mixed traffic.
UA-DETRAC~\cite{uadetrac} omits motorcycles. FishEye8K~\cite{fisheye8k}
is scooter-heavy but detection-only. TrafficMOT~\cite{liu2024trafficmot}
(2{,}102 Indian-CCTV videos) is the most comparable, but it is only
annotated at sparse keyframes. \Cref{tab:adjacency} summarizes these
differences.

\paragraph{Evaluation splits.}
Scene- or location-disjoint splits reduce overlap between training and
evaluation environments, as implemented in Waymo~\cite{waymo},
Cityscapes~\cite{cityscapes}, and ACDC~\cite{acdc}. Accordingly, we
implement a site-disjoint protocol for \um\ to prevent camera-specific
scene leakage and evaluate cross-site generalization in
motorcycle-dense traffic (\cref{sec:eval}).

\paragraph{Occluded re-identification and appearance tracking.}
A substantial body of work covers cross-camera person
re-identification under occlusion. The Occluded-DukeMTMC
dataset~\cite{miao2019pose} established a benchmark for this problem.
Subsequent methods include HOReID~\cite{wang2020horeid},
PAT~\cite{li2021pat}, TransReID~\cite{he2021transreid}, Feature
Completion~\cite{hou2022fc}, FED~\cite{wang2022fed},
PFD~\cite{wang2022pfd}, and recent surveys~\cite{peng2024occludedsurvey}.
In parallel, motion-only trackers such as
ByteTrack~\cite{bytetrack} and OC-SORT~\cite{ocsort} use no appearance.
End-to-end transformer
trackers~\cite{zhang2022motr,zhang2023motrv2,gao2023memotr,sambamotr}
and later track-by-detection
methods~\cite{yang2024hybridsort,stanojevic2024boosttrack,lv2024diffmot,liu2024sparsetrack}
belong to the same literature. \um\ provides per-box occlusion labels
on which these methods can be evaluated in multi-class traffic.

\begin{table*}[tbp]\centering
\scriptsize
\setlength{\tabcolsep}{3pt}
\caption{Closest 2D MOT and traffic-surveillance benchmarks. Statistics
refer to the tracking subset when a larger parent dataset exists.
Motorcycle labels are not treated as comparable when they are ignored
in evaluation or merged with bicycles and scooters.}
\label{tab:adjacency}
\begin{tabular}{L{2.3cm}L{1.75cm}L{1.75cm}L{1.65cm}L{2.65cm}L{2.45cm}L{2.45cm}}
\toprule
Dataset & Task & Scale & Camera & Motorcycle coverage & Temporal labels & Split \\
\midrule
MOT17~\cite{dendorfer2021motchallenge}
  & pedestrian MOT & 14 sequences & mixed
  & not evaluated & per-frame IDs & 7 train / 7 test sequences \\
MOT20~\cite{mot20}
  & pedestrian MOT & 8 sequences & elevated fixed
  & ignored in evaluation & per-frame IDs
  & 4 train / 4 test; one test-only scene \\
KITTI~\cite{kitti}
  & vehicle/\allowbreak pedestrian MOT & 50 sequences & vehicle-mounted
  & no motorcycle class & per-frame 2D/3D tracks
  & 21 train / 29 test sequences \\
BDD100K MOT~\cite{bdd100k}
  & multi-class MOT & 2{,}000 videos & vehicle-mounted
  & separate motor class & IDs at 5\,fps
  & 1{,}400 train / 200 val / 400 test \\
VisDrone-MOT2021~\cite{visdrone}
  & multi-class MOT & 96 sequences & drone
  & not evaluated & per-frame IDs
  & 56 train / 7 val / 33 test \\
UA-DETRAC~\cite{uadetrac}
  & vehicle MOT & 100 videos & fixed traffic
  & no motorcycle class & per-frame IDs
  & 60 train / 40 location-disjoint test \\
TrafficMOT~\cite{liu2024trafficmot}
  & multi-class MOT & 2{,}102 30-frame videos & fixed CCTV
  & separate bike and motorbike
  & 78 fully tracked; 2{,}024 first-frame-only
  & 27 / 51 fully annotated train/test videos \\
FishEye8K~\cite{fisheye8k}
  & detection & 8{,}000 images from 22 videos & fixed fisheye
  & Bike merges bicycles, motorcycles, scooters
  & no track IDs & camera-disjoint 70/30 \\
\midrule
\textbf{\um\ (ours)}
  & \textbf{multi-class MOT} & \textbf{601 clips} & \textbf{fixed CCTV}
  & \textbf{separate motorcycle; 2.38\,M boxes}
  & \textbf{per-frame IDs, occlusion, truncation}
  & \textbf{26 train / 6 validation sites} \\
\bottomrule
\end{tabular}
\end{table*}

\section{The \um\ Dataset}
\label{sec:dataset}

\paragraph{Collection.}
\um\ uses stationary traffic-surveillance cameras operated by the
Jakarta Transportation Agency (Dinas Perhubungan DKI Jakarta). The agency
granted access in response to an official written request. The elevated
cameras are located at intersections, along arterial roads, and on
overpasses. All footage comes from existing public infrastructure; no
camera was installed for this dataset. Each clip is a 10\,s segment at
the native resolution.

\begin{figure}[tbp]\centering
\includegraphics[width=0.6\linewidth]{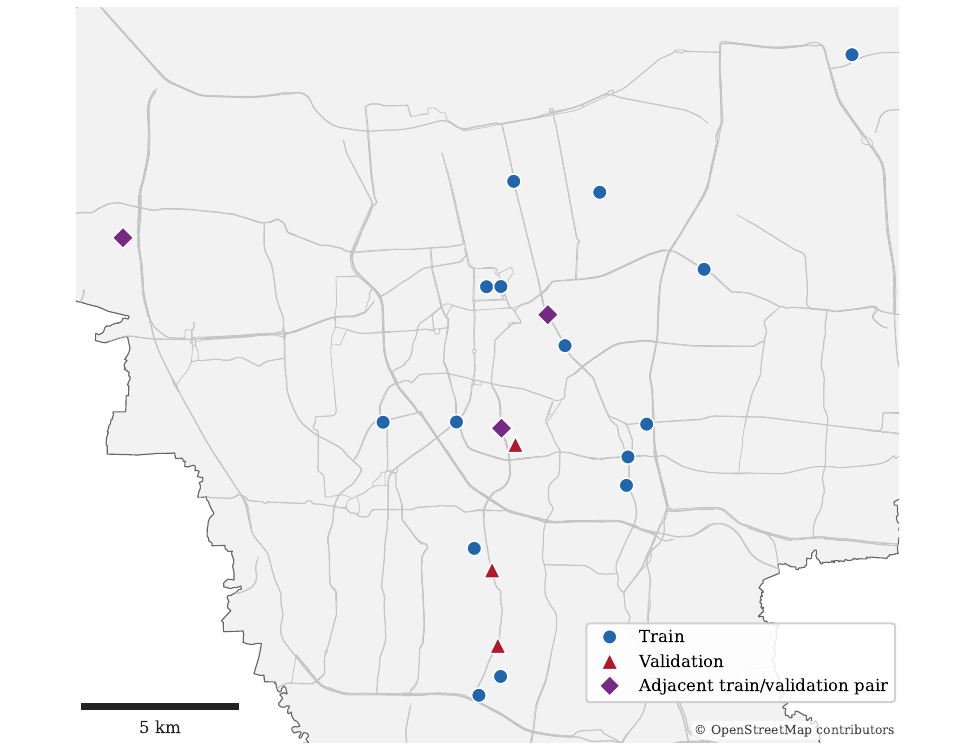}
\caption{Locations of the 32 \um\ sites in Jakarta. Cameras at adjacent
positions (N/S or E/W pairs) share one marker. Circles: training;
triangles: validation; diamonds: an adjacent training and validation
pair. \copyright\ OpenStreetMap contributors.}
\label{fig:site_map}
\end{figure}

\begin{figure*}[tbp]\centering
\includegraphics[width=\linewidth]{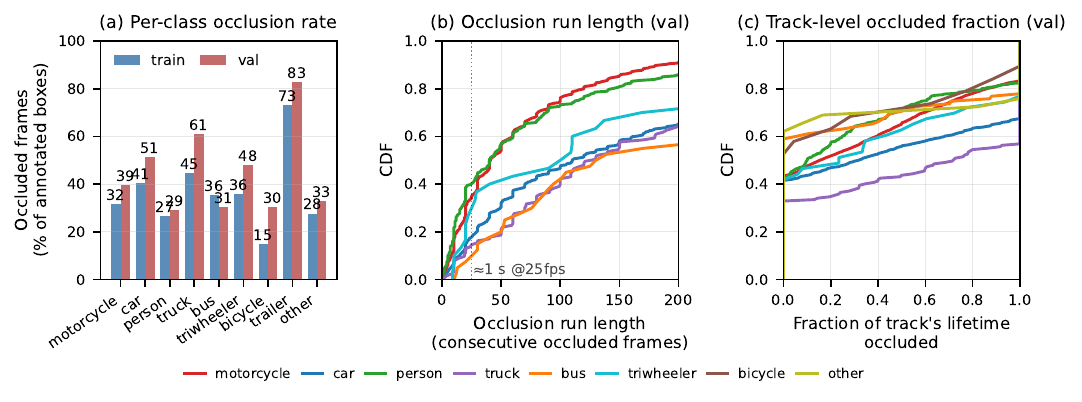}
\caption{\textbf{Occlusion prevalence and persistence in \um.}
\textbf{(a)} Per-class occlusion rate (\% of annotated boxes flagged
\texttt{occluded}). \textbf{(b)} CDF of occlusion-run length
(consecutive occluded frames): most motorcycle and car occlusion runs
span $\geq$25 frames. \textbf{(c)} CDF of the fraction of annotated
frames flagged \texttt{occluded} within each track segment. Panels
(b) and (c) show classes with at least 30 occlusion runs and 20 track
segments, respectively. Across the validation pool, occlusion is
sustained across consecutive frames and substantial portions of
annotated track segments.}
\label{fig:occlusion}
\end{figure*}

\paragraph{Sites and partition.}
\um\ contains footage from 32 geographically distinct sites provided by
the Jakarta Transportation Agency (\cref{fig:site_map}): 26 for training and 6 held out for
validation. Unless noted otherwise, every experiment uses this
site-disjoint split, so the evaluated locations do not appear in
training. The clips span congestion levels and day, night, and rain
conditions (\cref{sec:supp_stats}). Occlusion is frequent in the
validation set. \cref{fig:occlusion} shows per-class occlusion rates,
occlusion-run lengths, and the distribution of occluded time within
tracks.

\paragraph{Annotation.}
Annotators placed keyframes about every 10 frames in CVAT and checked
the interpolated boxes at least every 10 frames, correcting drift and
identity errors. An occluded box covers the object's full estimated
extent, not only its visible part. For each visible instance,
annotators assign one of nine classes: \texttt{motorcycle},
\texttt{car}, \texttt{person}, \texttt{truck}, \texttt{bus},
\texttt{bicycle}, \texttt{triwheeler}, \texttt{trailer}, or
\texttt{other}. Each instance also receives a track identifier and
binary \texttt{occluded} and \texttt{truncated} attributes. Following
the labeling guidelines, annotators mark \texttt{occluded} when an
instance is obscured by overlapping objects, scene clutter, or camera
obstruction.

\paragraph{Statistics.}
\Cref{tab:stats} summarizes \um. Motorcycles account for 58.7\% of boxes,
compared with pedestrian-dominated MOT17 and MOT20 and with about 0.7\%
motorcycles in COCO~\cite{coco}. Trailer, triwheeler, bicycle, and other
are far fewer than motorcycles and cars. \cref{sec:detection} reports
its effect on per-class detection. The class distribution reflects
Jakarta's mix of transport modes.

\begin{table}[tbp]\centering
\small
\caption{\um\ dataset statistics.}
\label{tab:stats}
\begin{tabular}{@{}l@{\hspace{5pt}}r@{}}
\toprule
Property & Value \\
\midrule
Annotated clips                                       & 601 (467 train / 134 val) \\
Annotated frames                                      & 145{,}192 \\
Total instance-boxes                                  & 4{,}049{,}315 \\
Unique ground-truth tracks                            & 32{,}935 \\
Unique filming sites                                  & 32 (26 train / 6 val) \\
Classes                                               & 9 \\
Native resolution                                     & $768\times576$--$3072\times1728$ \\
Clip duration                                         & $\sim$10\,s \\
Motorcycle / car / person boxes                       & 2.38\,M / 1.19\,M / 240\,k \\
Truck / bus boxes                                     & 78\,k / 61\,k \\
\shortstack[l]{Rare (trailer/triwheeler/\\other/bicycle)}
                                                       & 105\,k (2.6\,\%) \\
\bottomrule
\end{tabular}
\end{table}

\begin{figure}[tbp]\centering
\includegraphics[width=0.75\linewidth]{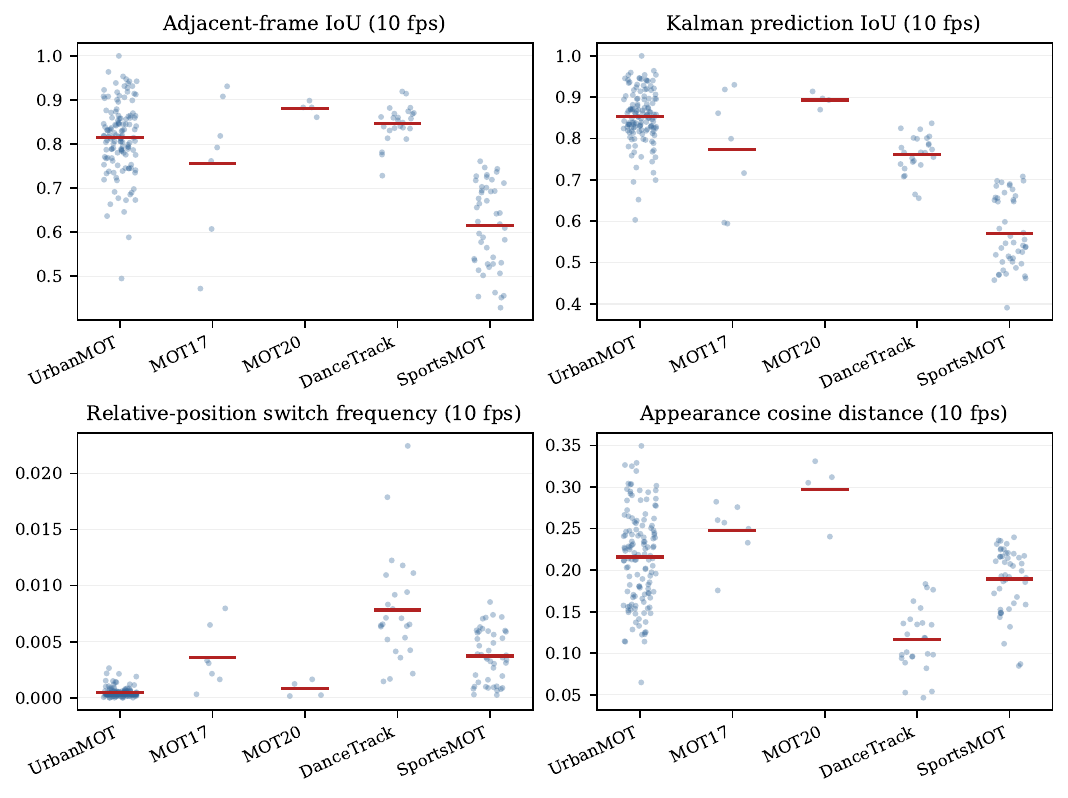}
\caption{Motion and appearance statistics of ground-truth tracks at
10\,fps (one dot per video; bar: mean). Higher Kalman-prediction IoU and
fewer relative-position switches mean smoother motion; appearance
distance is the mean cosine distance between co-existing identities.}
\label{fig:difficulty}
\end{figure}

\begin{figure}[tbp]\centering
\includegraphics[width=0.75\linewidth]{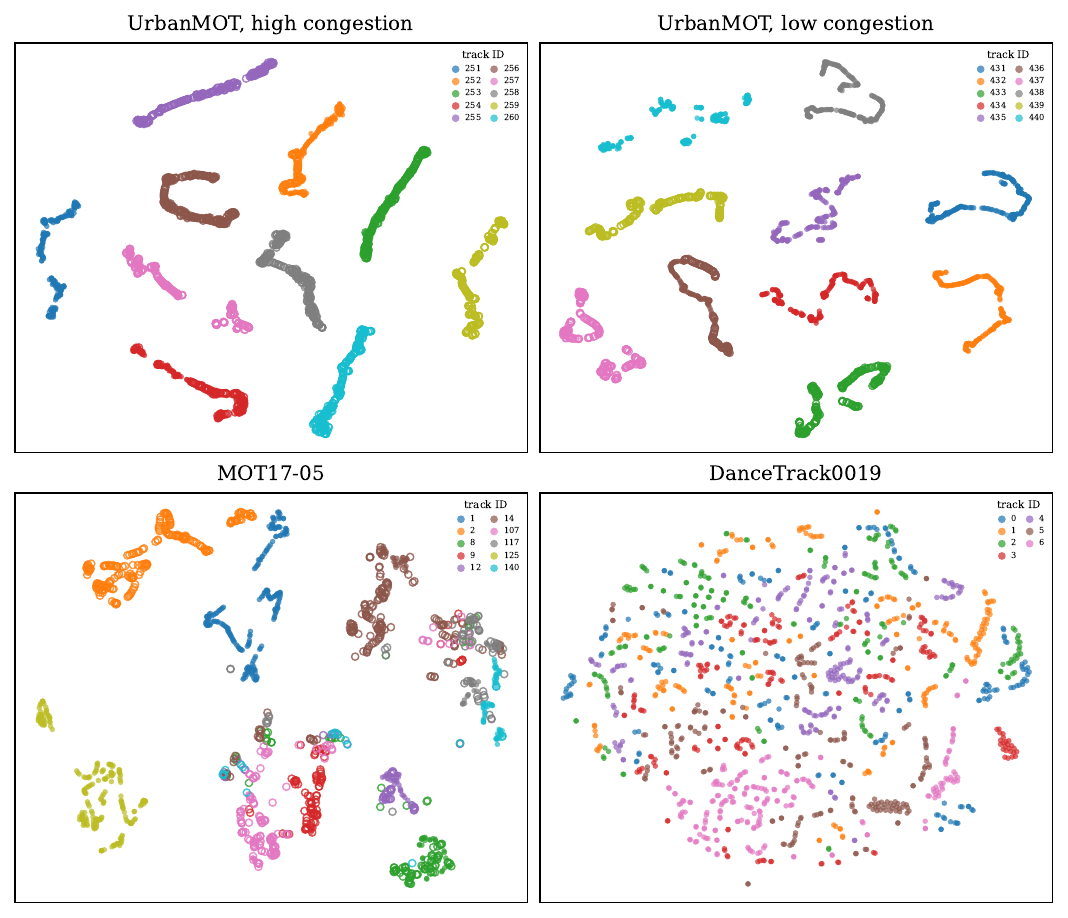}
\caption{t-SNE of DeepSORT ReID features for the longest tracks in the
first 200 frames of a high- and a low-congestion \um\ clip from the same
validation site, MOT17-05, and DanceTrack0019. Color: track; filled:
clean; hollow: occluded (DanceTrack has no occlusion labels).}
\label{fig:tsne}
\end{figure}

\paragraph{Motion and appearance.}
\Cref{fig:difficulty} compares \um\ with four MOT benchmarks at a common
10\,fps. \um\ has the fewest relative-position switches and the
second-highest Kalman-prediction IoU, so its motion is smooth. With all
ground-truth boxes given as detections, an IoU-only tracker reaches HOTA
98.9 on the validation clips. Appearance distance between co-existing
objects is 0.22, lower than in MOT17 (0.25) and MOT20 (0.30) but higher
than in DanceTrack (0.12). In a t-SNE of DeepSORT ReID features
(\cref{fig:tsne}), \um\ tracks form compact identity clusters, as in
MOT17, whereas DanceTrack identities overlap.

\paragraph{Occlusion.}
We call occlusion \emph{severe} when other annotated objects cover more
than 40\% of the target box. This is close to the 35\% threshold for
heavy occlusion in pedestrian benchmarks~\cite{dollar2012caltech,zhang2017citypersons}.
By this definition, 36.7\% of validation boxes are severely occluded.
Occlusion in \um\ is also common and persistent
(\cref{fig:occlusion}). In the validation set, 56.7\% of motorcycle
tracks and 58.4\% of car tracks are occluded in at least one frame of
their visible lifetime. The median car track is occluded for 31.6\% of
its frames. Of the occlusion runs, 66\% for motorcycles and 82\% for
cars last at least 25 consecutive frames. For trucks, buses, and
trailers, the median run lasts 125 to 210 frames.

\section{Evaluation Protocol and Detection Baselines}
\label{sec:eval}
\label{sec:detection}

The evaluation protocol uses 467 training clips from 26 camera sites
and 134 validation clips from 6 other sites.
No camera site is shared, so the validation locations are unseen during
training.

\paragraph{Detection baseline.}
The detection baseline is YOLOX-m, initialized from COCO and trained for
30 epochs under the site-disjoint protocol. \Cref{tab:det} reports
AP$_{50:95}$ and AP$_{50}$ on the held-out sites. Buses reach the highest
AP$_{50}$, $0.767$, and trailers the lowest, $0.0003$. Trailer training
annotations comprise 96 tracks across 23 clips, so repeated frames add
little example diversity. Motorcycles, the majority class, reach an
AP$_{50}$ of $0.628$. Under the random-frame protocol, mean AP$_{50:95}$
rises from $0.238$ to $0.660$, because frames adjacent to the validation
frames are in training. We therefore report site-disjoint results.

\begin{table}[tbp]\centering
\scriptsize
\caption{\textbf{YOLOX-m detection performance under site-disjoint and
random-frame protocols.} The site-disjoint protocol holds out six
complete camera sites; the random-frame protocol holds out 20\% of
frames while retaining adjacent frames from the same clips in training.
Each model is evaluated on its protocol's corresponding validation
split; the columns therefore measure sensitivity to the evaluation
protocol rather than performance on identical images.}
\label{tab:det}
\setlength{\tabcolsep}{3.2pt}
\begin{tabular}{lrrrr}
\toprule
& \multicolumn{2}{c}{Site-disjoint} &
\multicolumn{2}{c}{Random-frame} \\
\cmidrule(lr){2-3}\cmidrule(lr){4-5}
Class & AP$_{50:95}$ & AP$_{50}$ & AP$_{50:95}$ & AP$_{50}$ \\
\midrule
motorcycle   & 0.300 & 0.628  & 0.550 & 0.871 \\
car          & 0.443 & 0.735  & 0.713 & 0.945 \\
person       & 0.098 & 0.269  & 0.429 & 0.816 \\
truck        & 0.303 & 0.435  & 0.753 & 0.947 \\
bus          & 0.494 & 0.767  & 0.786 & 0.965 \\
bicycle      & 0.209 & 0.343  & 0.569 & 0.859 \\
triwheeler   & 0.205 & 0.332  & 0.636 & 0.893 \\
other        & 0.086 & 0.153  & 0.653 & 0.935 \\
trailer      & 0.0001 & 0.0003 & 0.851 & 0.977 \\
\midrule
\textbf{Mean} & \textbf{0.238} & \textbf{0.407} &
\textbf{0.660} & \textbf{0.912} \\
\bottomrule
\end{tabular}\\[2pt]
\end{table}

\section{Tracker Benchmark}
\label{sec:trackers}

We evaluate eight trackers from three paradigms on the 134
site-disjoint validation clips. Every tracker receives the same
detections from the site-disjoint YOLOX-m model. Scores are computed
with TrackEval~\cite{trackeval}.

\begin{itemize}\itemsep0pt
  \item \textbf{Motion-only}: ByteTrack~\cite{bytetrack},
    OC-SORT~\cite{ocsort}. Kalman-based association without appearance
    features.
  \item \textbf{Motion+ReID}: BoT-SORT~\cite{botsort},
    DeepOC-SORT~\cite{deepocsort}, Hybrid-SORT~\cite{yang2024hybridsort},
    and TrackTrack~\cite{shim2025tracktrack}. These methods combine motion
    and appearance cues.
  \item \textbf{Appearance-primary}: DeepSORT~\cite{deepsort} and
    StrongSORT~\cite{strongsort}. Appearance features play the primary
    role in association.
\end{itemize}

\Cref{tab:trackers_classagnostic} gives the class-agnostic TrackEval
results. Each tracker uses its own ReID configuration.

\paragraph{ByteTrack and TrackTrack define the accuracy--efficiency frontier.}
Among the eight trackers, TrackTrack has the highest HOTA (53.83),
AssA (71.81), and IDF1 (66.18), and the fewest identity switches (896).
ByteTrack reaches a HOTA of 52.87 at 24.44\,fps, against 1.79\,fps for
TrackTrack under the same A100 protocol, and is 13.7 times faster.

\paragraph{Appearance-primary trackers record the most identity switches.}
DeepSORT and StrongSORT record 3{,}272 and 2{,}829 identity switches, the
two highest counts among the eight trackers. ByteTrack records 1{,}480
and TrackTrack 896. These counts reflect association logic together
with the choice of ReID model, so they do not isolate appearance.

\paragraph{Motion+ReID performance varies substantially.}
Among the four Motion+ReID trackers, HOTA scores range from 51.31 to
53.83, and the number of identity switches spans from 896 to 1{,}961.
TrackTrack achieves the highest HOTA and the fewest identity switches
within this group, whereas Hybrid-SORT records the lowest HOTA and DeepOC-SORT the
most identity switches.
The Motion+ReID label does not by itself beat a motion-only tracker.
What matters is how each method combines the two cues.

\begin{table*}[tbp]\centering
\small
\caption{Class-agnostic TrackEval benchmark on \um\ val (134
site-disjoint clips), using the same site-disjoint YOLOX-m detector for all trackers. Columns:
detection\,$\to$\,HOTA\,$\to$\,association\,$\to$\,MOTA family\,$\to$\,ID\,$\to$\,counts.
\textbf{Bold}: best HOTA and FPS.}
\label{tab:trackers_classagnostic}
\setlength{\tabcolsep}{2.15pt}
\resizebox{\linewidth}{!}{%
\begin{tabular}{llrrrrrrrrrrrr}
\toprule
Paradigm       & Tracker              & DetA  & DetRe & DetPr & HOTA  & AssA  & AssRe & AssPr & MOTA  & MOTP  & IDF1  & IDSW    & FPS  \\
\midrule
Motion         & ByteTrack            & 41.18 & 49.75 & 63.06 & 52.87          & 69.45 & 75.79 & 82.34 & 41.86 & 78.83 & 65.51 & 1{,}480 & \textbf{24.4} \\
Motion         & OC-SORT              & 39.70 & 46.04 & 66.79 & 51.64          & 68.64 & 74.19 & 84.07 & 41.65 & 80.00 & 63.45 & 1{,}926 & 20.8 \\
Motion+ReID    & BoT-SORT             & 40.27 & 47.14 & 66.01 & 52.35          & 69.62 & 75.42 & 83.84 & 42.03 & 79.83 & 64.45 & 1{,}623 & 14.8 \\
Motion+ReID    & DeepOC-SORT          & 39.70 & 46.04 & 66.78 & 51.65          & 68.68 & 74.22 & 84.12 & 41.65 & 80.00 & 63.42 & 1{,}961 & 14.7 \\
Motion+ReID    & Hybrid-SORT          & 39.85 & 46.27 & 66.71 & 51.31          & 67.51 & 75.55 & 80.32 & 41.86 & 79.97 & 62.42 & 1{,}105 & 15.5$^\dagger$ \\
Motion+ReID    & TrackTrack           & 41.30 & 50.20 & 62.94 & \textbf{53.83} & 71.81 & 78.02 & 83.27 & 41.23 & 79.36 & 66.18 & 896     & 1.8 \\
Appearance-primary & DeepSORT         & 37.95 & 44.40 & 64.50 & 48.50          & 63.50 & 70.79 & 77.53 & 38.91 & 78.83 & 60.08 & 3{,}272 & 17.8 \\
Appearance-primary & StrongSORT       & 40.00 & 46.92 & 65.72 & 51.66          & 68.18 & 73.81 & 83.88 & 41.37 & 79.80 & 63.70 & 2{,}829 & 14.5 \\
\bottomrule
\end{tabular}}
\vspace{2pt}

\parbox{\textwidth}{\footnotesize Appearance configurations: BoT-SORT,
DeepOC-SORT, and StrongSORT use OSNet-x0.25 trained on MSMT17;
Hybrid-SORT uses OSNet-IBN-x1.0 fine-tuned on UrbanMOT; DeepSORT uses
the UrbanMOT-trained WRN; and TrackTrack uses its MOT17-pretrained
SBS-S50 model. $^\dagger$Hybrid-SORT FPS was timed with OSNet-x0.25 and
is indicative only.}
\end{table*}

\section{Limitations}
\label{sec:discussion}

Three limits qualify these results.
First, trailer has 96 training tracks in 23 clips and 16 validation
tracks in nine clips, far fewer independent tracks and clips than the
common classes.
Second, no formal inter-annotator agreement study was conducted; one author reviewed every annotation batch.
Third, three validation cameras are adjacent to a training camera on the
same road and face the opposite direction; their views do not overlap.

\section{Ethics, Privacy, and License}
\label{sec:ethics}

\paragraph{Collection authority and de-identification.}
\um\ is constructed from footage provided by the Jakarta Transportation
Agency (Dinas Perhubungan DKI Jakarta) following an official written
request. The agency operates all 32 stationary traffic-surveillance
cameras for traffic management; all footage originates from existing
public infrastructure, and no cameras were installed for this project.
Article~17 of the Law of the Republic of Indonesia Number 27 of 2022 on
Personal Data Protection~\cite{indonesia_pdp_2022} permits such cameras
in public places for traffic operation and traffic-information analysis,
provided that notice is displayed and the cameras are not used to
identify individuals. All 601 clips undergo
two-stage automated anonymization: synthetic face replacement via
DeepPrivacy2~\cite{deepprivacy2}, followed by geometric blurring of the
plate zone in the lower-center region of each vehicle box. Unredacted footage
is not distributed. No institutional ethics review was conducted, because
the footage was provided by the operating agency for traffic analysis and
the study involves no interaction with the people recorded; individual
consent was therefore not obtained.

\paragraph{License.}
The anonymized clips, annotations, and code will be released under
Creative Commons Attribution 4.0 (CC BY 4.0). Unredacted footage is not distributed. The release
includes responsible-use guidance against re-identification and a channel through which removal requests are processed within 30
days.

\section{Conclusion}
\label{sec:conclusion}

\um\ is a densely annotated, site-disjoint benchmark for multi-object
tracking in motorcycle-dense urban traffic. Among eight trackers,
TrackTrack and ByteTrack are the accuracy and throughput extremes.
\um\ can be used to evaluate both full tracking systems and methods
that target appearance association under occlusion.

\section*{Acknowledgements}
This research was supported by the Science and Technology Research
Partnership for Sustainable Development (SATREPS), the Japan Science and
Technology Agency (JST) / Japan International Cooperation Agency (JICA),
Grant No.\ JPMJSA2405. It is also partially supported by Initiative on Recommendation
Program for Young Researchers and Woman Researchers, Information
Technology Center, The University of Tokyo.

{
  \small

}

\clearpage
\appendix
\renewcommand{\thesection}{\Alph{section}}

\noindent Contents:
\cref{sec:supp_stats} additional dataset statistics;
\cref{sec:supp_difficulty} motion and appearance characteristics;
\cref{sec:supp_annotation} annotation protocol;
\cref{sec:supp_impl} implementation details;
\cref{sec:supp_condition} results by lighting and weather;
\cref{sec:supp_congestion} results by congestion;
\cref{sec:supp_class} per-class results;
\cref{sec:supp_qual} qualitative examples;
\cref{sec:supp_license} license.
Unless stated otherwise, tracking results are class-agnostic TrackEval
scores (IoU 0.5) on the 134 site-disjoint validation clips, using the same
YOLOX-m detections as \cref{tab:trackers_classagnostic}.

\section{Additional Dataset Statistics}
\label{sec:supp_stats}

\begin{figure}[H]\centering
\includegraphics[width=\linewidth]{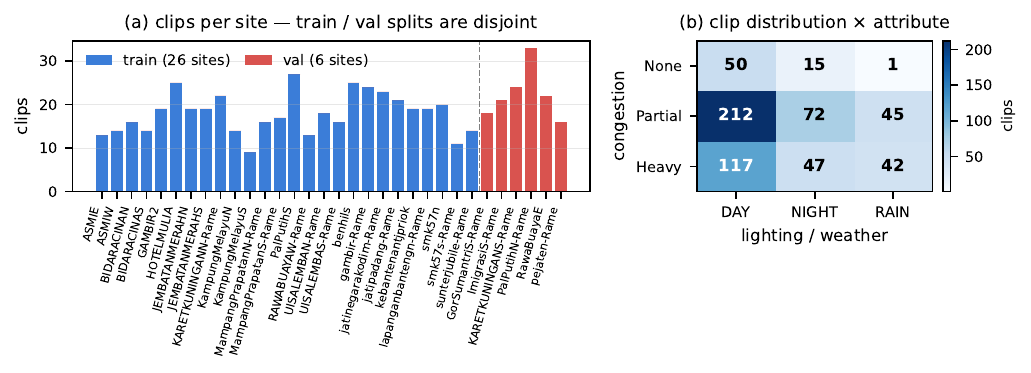}
\caption{\textbf{Site-disjoint partition.} (a) Per-site clip counts for
the 26 training and 6 validation sites. (b) Clip distribution by
congestion and lighting/weather.}
\label{fig:supp_split}
\end{figure}

\paragraph{Source archive.}
The 601 clips were selected from a raw archive of 471 readable recordings
totaling 846.2\,h. Source cameras differ in resolution
(\cref{tab:supp_res}) and coded frame rate (10--30\,fps,
\cref{tab:supp_sites}). Annotation and all baselines operate on frames
resampled to $960\times540$. \Cref{fig:supp_split} shows the
site-disjoint split and the clip distribution by condition.

\begin{table}[H]\centering\scriptsize
\caption{Native source resolution of the 601 clips.}
\label{tab:supp_res}
\begin{tabular}{lr}
\toprule
Resolution & Clips \\
\midrule
$768\times576$   & 21 \\
$1280\times720$  & 291 \\
$1920\times1080$ & 220 \\
$2880\times1620$ & 36 \\
$3072\times1728$ & 33 \\
\midrule
Total & 601 \\
\bottomrule
\end{tabular}
\end{table}

\paragraph{Split statistics.}
\Cref{tab:supp_split} compares the two splits. The class mix is nearly
identical (58.7\% motorcycle boxes in both), whereas the validation sites
are denser (34.4 vs.\ 25.9 objects per frame) and more occluded (42.8\% vs.\
34.5\% of boxes flagged \texttt{occluded}). The held-out evaluation is
therefore harder than the training distribution, not easier.

\begin{table}[H]\centering\scriptsize
\caption{Statistics by split.}
\label{tab:supp_split}
\begin{tabular}{lrr}
\toprule
 & Train (26 sites) & Val (6 sites) \\
\midrule
Clips & 467 & 134 \\
Frames & 111{,}471 & 33{,}721 \\
Boxes & 2{,}888{,}476 & 1{,}160{,}839 \\
Tracks & 24{,}683 & 8{,}252 \\
Motorcycle share of boxes & 58.7\% & 58.7\% \\
Occluded boxes & 34.5\% & 42.8\% \\
Mean objects per frame & 25.9 & 34.4 \\
\bottomrule
\end{tabular}
\end{table}

\paragraph{Per-site summary.}
\Cref{tab:supp_sites} lists all 32 sites. Site identifiers are anonymized;
\cref{fig:site_map} shows the site locations.

\begin{table}[H]\centering\scriptsize
\caption{Per-site summary. FPS is the coded nominal stream rate (range
where clips differ). D/N/R: day/night/rain clips.}
\label{tab:supp_sites}
\setlength{\tabcolsep}{2.5pt}
\begin{tabular}{llllrlr}
\toprule
Site & Split & Resolution & FPS & Clips & D/N/R & Boxes \\
\midrule
S01 & train & 1920$\times$1080 & 30 & 13 & 11/2/0 & 70.1\,k \\
S02 & train & 1280$\times$720 & 25 & 14 & 11/3/0 & 88.0\,k \\
S03 & train & 2880$\times$1620 & 10--30 & 16 & 13/3/0 & 62.2\,k \\
S04 & train & 1920$\times$1080$^\ast$ & 10--30 & 14 & 13/1/0 & 74.0\,k \\
S05 & train & 1280$\times$720 & 25--27 & 19 & 12/5/2 & 137.8\,k \\
S06 & val & 1280$\times$720 & 17 & 18 & 13/3/2 & 64.2\,k \\
S07 & train & 1280$\times$720 & 25 & 25 & 13/6/6 & 150.3\,k \\
S08 & val & 768$\times$576 & 25 & 21 & 11/6/4 & 89.8\,k \\
S09 & train & 1280$\times$720 & 24 & 19 & 13/6/0 & 65.2\,k \\
S10 & train & 1280$\times$720 & 24 & 19 & 14/3/2 & 44.9\,k \\
S11 & train & 1280$\times$720 & 25 & 22 & 11/3/8 & 259.3\,k \\
S12 & val & 1280$\times$720 & 25 & 24 & 14/6/4 & 238.3\,k \\
S13 & train & 1920$\times$1080 & 30 & 14 & 8/2/4 & 151.2\,k \\
S14 & train & 1920$\times$1080 & 30 & 9 & 7/2/0 & 60.3\,k \\
S15 & train & 3072$\times$1728 & 25 & 16 & 9/3/4 & 158.4\,k \\
S16 & train & 3072$\times$1728 & 25 & 17 & 11/4/2 & 130.5\,k \\
S17 & val & 1920$\times$1080 & 30 & 33 & 13/11/9 & 240.8\,k \\
S18 & train & 1280$\times$720 & 25 & 27 & 15/6/6 & 101.9\,k \\
S19 & train & 1280$\times$720 & 25 & 13 & 9/4/0 & 154.2\,k \\
S20 & val & 1280$\times$720 & 25 & 22 & 16/6/0 & 297.6\,k \\
S21 & train & 1920$\times$1080 & 25 & 18 & 13/3/2 & 75.2\,k \\
S22 & train & 1920$\times$1080 & 25 & 16 & 11/3/2 & 72.7\,k \\
S23 & train & 1920$\times$1080 & 25 & 25 & 23/1/1 & 106.4\,k \\
S24 & train & 1920$\times$1080 & 25 & 24 & 9/8/7 & 122.7\,k \\
S25 & train & 1280$\times$720 & 24 & 23 & 13/6/4 & 299.0\,k \\
S26 & train & 1920$\times$1080 & 10 & 21 & 11/6/4 & 68.9\,k \\
S27 & train & 1920$\times$1080 & 25 & 19 & 13/6/0 & 104.4\,k \\
S28 & train & 2880$\times$1620 & 25--26 & 19 & 12/5/2 & 96.2\,k \\
S29 & val & 1280$\times$720 & 25 & 16 & 11/3/2 & 230.1\,k \\
S30 & train & 1280$\times$720$^\ast$ & 20--25 & 20 & 10/3/7 & 71.9\,k \\
S31 & train & 1280$\times$720 & 18--21 & 11 & 7/2/2 & 45.7\,k \\
S32 & train & 1920$\times$1080 & 25 & 14 & 9/3/2 & 117.3\,k \\
\midrule
\multicolumn{4}{l}{Total (26 train / 6 val)} & 601 & 379/134/88 & 4.05\,M \\
\bottomrule
\end{tabular}\\[2pt]
{\scriptsize $^\ast$S04 includes one $2880\times1620$ clip; S30 includes one $1920\times1080$ clip.}
\end{table}

\begin{figure}[H]\centering
\begin{tabular}{@{}ccc@{}}
\includegraphics[width=0.31\linewidth]{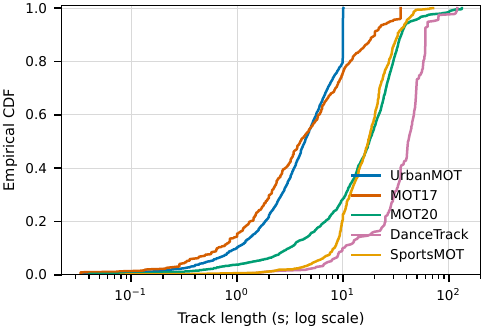} &
\includegraphics[width=0.31\linewidth]{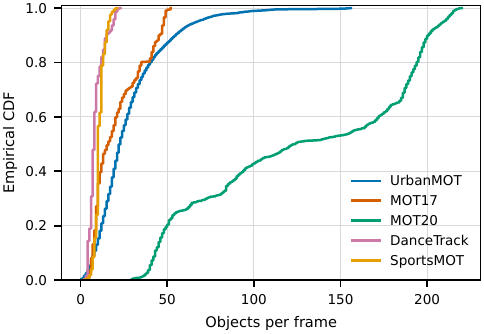} &
\includegraphics[width=0.31\linewidth]{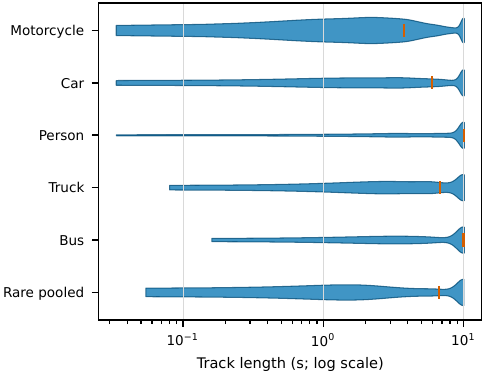} \\
(a) Track length & (b) Objects per frame & \makecell[t]{(c) \um\ track length\\per class}
\end{tabular}
\caption{Distribution comparison with MOT17, MOT20, DanceTrack, and SportsMOT.}
\label{fig:supp_cmp}
\end{figure}

\paragraph{Comparison with other MOT benchmarks.}
\Cref{tab:supp_cmp} and \cref{fig:supp_cmp} compare \um\ with MOT17,
MOT20, DanceTrack, and SportsMOT, all computed from the annotation files with
identical scripts. \um\ has 5.52 new tracks per second, above MOT17 (2.55),
SportsMOT (0.58), and DanceTrack (0.21) and below MOT20 (6.20): traffic constantly enters and
leaves the view, so trackers must repeatedly initialize and terminate
tracks. Its density (27.9 objects per frame) lies between MOT17 and MOT20,
but it is spread over nine classes of very different sizes. Tracks are
shorter (median 4.4\,s) mainly because clips are about 10\,s long: 81.2\%
of tracks touch the first or last frame of their clip, so track length in
\um\ reflects the clip duration rather than how long road users stay in
view. \Cref{fig:supp_cmp}(c) shows track length per class.

\begin{table}[H]\centering\scriptsize
\caption{Dataset statistics computed from local annotation files with the
same scripts. MOT17/MOT20: train split, evaluated pedestrians only;
DanceTrack: validation split; SportsMOT: train+val. Occlusion definitions differ (\um: binary
annotator flag; MOT: visibility ratio $<0.5$) and are not directly
comparable.}
\label{tab:supp_cmp}
\setlength{\tabcolsep}{3pt}
\begin{tabular}{lrrrrrrrrr}
\toprule
Dataset & Videos & Frames & Tracks & Boxes & Classes & \makecell{Track length\\median (s)} & \makecell{Objects\\/ frame} & \makecell{New tracks\\/ s} & Occluded \\
\midrule
\um\ (train+val) & 601 & 145{,}192 & 32{,}935 & 4.05\,M & 9 & 4.4 & 27.9 & 5.52 & 36.9\% (flag) \\
MOT17 (train)    & 7   & 5{,}316   & 546     & 112\,k & 1 & 4.0 & 21.1 & 2.55 & 40.9\% (vis.\ $<0.5$) \\
MOT20 (train)    & 4   & 8{,}931   & 2{,}215 & 1.13\,M & 1 & 17.8 & 127.0 & 6.20 & 45.6\% (vis.\ $<0.5$) \\
DanceTrack (val) & 25  & 25{,}508  & 273     & 225\,k & 1 & 41.5 & 8.8 & 0.21 & --- \\
SportsMOT (train+val) & 90 & 55{,}544 & 1{,}280 & 608\,k & 1 & 17.4 & 10.9 & 0.58 & --- \\
\bottomrule
\end{tabular}
\end{table}

\section{Motion and Appearance Characteristics}
\label{sec:supp_difficulty}

Following the analyses of DanceTrack~\cite{sun2022dancetrack} and
SportsMOT~\cite{sportsmot}, \cref{fig:difficulty} compares per-video
motion and appearance statistics computed from ground-truth boxes with
identical scripts. Frame rates are resampled to a common 10\,fps.
\textbf{Adjacent-frame IoU} (higher = slower motion) is 0.81 for \um,
between MOT17 (0.76) and DanceTrack (0.85) and well above SportsMOT (0.62).
\textbf{Kalman prediction IoU} (higher = more linear motion) is 0.85: road
users move smoothly along lanes, unlike dancers (0.76) and athletes (0.57).
\textbf{Relative-position switches} between overlapping objects are the
rarest of all datasets ($4.6\times10^{-4}$, vs.\ $7.8\times10^{-3}$ for
DanceTrack), as lane traffic rarely changes order. \textbf{Appearance
distance} between co-existing objects (DeepSORT ReID, cosine) is 0.22, lower
than MOT17 (0.25) and MOT20 (0.30) but higher than DanceTrack (0.12).

\section{Annotation Protocol}
\label{sec:supp_annotation}

\paragraph{Annotators and training.}
Annotation was carried out by 17 civil-engineering students familiar with
Jakarta's road traffic. Each annotator studied a written labeling guideline
and completed a trial set; only annotators who passed the trial set were
assigned production batches.

\paragraph{Procedure.}
Clips were annotated in CVAT as tracks. Annotators placed keyframes at
intervals of roughly 10 frames, with CVAT interpolating the boxes in between; interpolated boxes were
checked at least every 10 frames and corrected wherever they drifted or
the identity moved to another object. Each instance receives a bounding box, one of nine class labels,
a track identifier persistent within the clip, and binary
\texttt{occluded} and \texttt{truncated} attributes. Track-preserving CVAT
XML is retained as the source of truth because some format conversions
discard the per-box attributes.

\paragraph{Class definitions.}
Riders are never annotated as separate \texttt{person} instances; they are
part of their vehicle's box.
\begin{itemize}[leftmargin=*]
  \item \texttt{motorcycle}: motorized two-wheelers, including scooters,
        ojek, motorcycles with cargo boxes, and motorcycles with small local
        side-cart modifications that remain two-wheeled.
  \item \texttt{car}: light four-wheelers (sedan, MPV, SUV, hatchback, taxi,
        car-based patrol vehicles and ambulances, light pickups, small vans),
        including van-shaped microbuses and \emph{angkot}.
  \item \texttt{bus}: large-capacity passenger vehicles (city/BRT,
        intercity, tour buses).
  \item \texttt{truck}: medium-to-heavy goods vehicles traveling as a
        single unit (dump, box, and large flatbed trucks).
  \item \texttt{trailer}: tractor--trailer combinations, annotated as one
        object including the tractor unit.
  \item \texttt{triwheeler}: three-wheelers, mostly motorized (\eg,
        \emph{bajaj}, three-wheeled cargo and passenger vehicles).
  \item \texttt{bicycle}: pedal bicycles; motorized two-wheelers go to
        \texttt{motorcycle}.
  \item \texttt{person}: pedestrians in or next to the carriageway who may
        interact with traffic (crossing, standing on the road or median).
        Pedestrians away from the traffic area are not annotated.
  \item \texttt{other}: road users outside the classes above but relevant
        to tracking (\eg, forklifts or small construction vehicles). It is
        not used for uncertain cases; boundary rules between classes are
        applied instead.
\end{itemize}

\paragraph{What is annotated.}
All moving road users are annotated whenever the annotator is confident of
the object and its class. Boxes are tight around the object. Each box
carries one of three visibility states:
\begin{itemize}[leftmargin=*]
  \item \textbf{Occluded:} the object is partly hidden by another object,
        scene clutter, glare, or a camera obstruction. The box covers the
        object's full estimated extent, kept consistent with its size in
        neighboring unoccluded frames, rather than only the visible part.
  \item \textbf{Truncated:} the object extends beyond the image border; the
        box is clipped at the border.
  \item \textbf{Outside:} the object is completely hidden or has left the
        frame; no box is drawn and the track is paused.
\end{itemize}
When an object reappears after being fully hidden and is clearly the same
road user, it keeps its original track identifier. Track identities in
\um\ therefore persist through full occlusions, which matters for
evaluating re-association.

\paragraph{Quality control.}
Every production batch was reviewed in full by a single expert reviewer
(one of the authors). Batches with errors were returned to the annotator
with feedback, revised, and reviewed again, repeating until the batch was
accepted. A single reviewer for all batches keeps labeling decisions
consistent across the dataset.

\paragraph{Limitations.}
A formal inter-annotator agreement study was not conducted for this
release, so we do not report agreement statistics. Annotation noise,
particularly in the subjective \texttt{occluded} flag and in box extent
under partial occlusion, remains a limitation.

\section{Implementation Details}
\label{sec:supp_impl}

\paragraph{Detector.}
\Cref{tab:supp_yolox} gives the YOLOX-m recipe used for all reported
detections. Training used $544\times960$ inputs; tracking and timing use
$640\times1088$ inference.

\begin{table}[H]\centering\scriptsize
\caption{YOLOX-m training recipe (site-disjoint protocol).}
\label{tab:supp_yolox}
\setlength{\tabcolsep}{3pt}
\begin{tabular}{@{}ll@{}}
\toprule
Initialization & COCO YOLOX-m; 9-class head re-initialized \\
Input size & $544\times960$; multiscale 12--22$\times$32\,px \\
Epochs & 30 (1 warm-up; final 10 without augmentation) \\
Batch & 384 (96 per GPU $\times$ 4) \\
Optimizer & SGD, Nesterov, momentum 0.9, wd $5\times10^{-4}$ \\
Learning rate & 0.003 at batch 384; warm cosine, min.\ ratio 0.05 \\
Augmentation & Mosaic, MixUp, rot.\ $10^\circ$, transl.\ 0.1, scale 0.1--2, shear 2 \\
Precision & FP16 \\
Hardware / time & 4$\times$ NVIDIA GH200 96\,GB; 13.9\,h \\
Evaluation & conf.\ 0.01, NMS 0.7 \\
\bottomrule
\end{tabular}
\end{table}

\paragraph{Trackers.}
All trackers consume the same YOLOX-m checkpoint (internal confidence 0.001,
NMS 0.7) followed by the tracker-specific filter in
\cref{tab:supp_trk}. TrackTrack follows its own two-NMS workflow (launch
confidence 0.05; NMS 0.80 and 0.95). Gaussian interpolation (interval 30,
$\tau{=}12$) is applied by TrackTrack's default pipeline; AFLink is not used.

\begin{table}[H]\centering\scriptsize
\caption{Tracker configurations used for \cref{tab:trackers_classagnostic}.}
\label{tab:supp_trk}
\setlength{\tabcolsep}{3pt}
\resizebox{\linewidth}{!}{%
\begin{tabular}{lllll}
\toprule
Tracker & Detection thresholds & Association & Track life cycle & Appearance / CMC \\
\midrule
ByteTrack   & track 0.5 (prefilter 0.1) & match 0.8 & buffer 30 & --- \\
OC-SORT     & det 0.3 (min conf.\ 0.5) & IoU 0.3, inertia 0.2 & max age 30, min hits 3, $\Delta t{=}3$ & --- \\
BoT-SORT    & high 0.5, low 0.1, new 0.6 & match 0.8, prox.\ 0.5, app.\ 0.25 & buffer 30, min hits 3 & OSNet-x0.25 (MSMT17); ECC \\
DeepOC-SORT & det 0.3 & IoU 0.3, emb.\ weight 0.5 & max age 30, min hits 3, $\Delta t{=}3$ & OSNet-x0.25 (MSMT17); CMC \\
Hybrid-SORT & det 0.5, low 0.1 & IoU 0.3, high-score 0.7 & max age 30, min hits 3, BYTE & OSNet-IBN-x1.0 (\um-finetuned); ECC \\
TrackTrack  & det 0.60, init 0.60 & match 0.80 & min length 3, lost $2\times$fps & SBS-S50 (MOT17) \\
DeepSORT    & min conf.\ 0.3 & cos.\ 0.2, IoU 0.7 & max age 70, $n_\text{init}{=}3$ & WRN (\um-finetuned) \\
StrongSORT  & det 0.3 & cos.\ 0.2, IoU 0.7, EMA 0.9 & max age 30, $n_\text{init}{=}3$ & OSNet-x0.25 (MSMT17) \\
\bottomrule
\end{tabular}}
\end{table}

\paragraph{Runtime protocol.}
FPS is measured on one NVIDIA A100-SXM4-40GB over three common validation
clips (10 warm-up frames each; 739 timed frames), with CUDA synchronization
per frame. The timed region includes detector pre-processing, forward pass,
NMS, ReID (where used), and the tracker update; it excludes video decoding,
model construction, and file I/O. The Hybrid-SORT timing was obtained with
OSNet-x0.25 rather than the OSNet-IBN-x1.0 model used for its accuracy, so
its FPS is indicative only. The same note appears in \cref{tab:trackers_classagnostic}.

\section{Results by Lighting and Weather}
\label{sec:supp_condition}

\Cref{tab:supp_cond} splits the validation set by condition.
\textbf{Rain is not the hardest condition in \um.} Every tracker scores its
highest HOTA on RAIN clips. These clips are, however, less dense (25.1
vs.\ 43.3 objects per frame for DAY) and less occluded (37.7\% vs.\ 45.3\%),
and their detection AP$_{50}$ is higher (56.5 vs.\ 41.9); 9 of the 21 RAIN
clips also come from a single validation site. The condition label is thus
confounded with scene density, which dominates difficulty.

\textbf{Night lowers association, not HOTA.} NIGHT clips are the least
dense (21.3 objects per frame) and least occluded (35.5\%), with
detection AP$_{50}$ comparable to DAY (43.6 vs.\ 41.9). Seven of eight
trackers score 0.2--1.9 HOTA higher than on DAY because DetA rises
(\eg, ByteTrack $39.7\to40.9$), but AssA is lower for all eight, by
0.4--6.1 (\eg, ByteTrack $68.9\to68.2$). Hybrid-SORT loses the most
association ($68.1\to62.0$) and is the only tracker whose HOTA drops.

\begin{table}[H]\centering\scriptsize
\caption{Results by condition on \um\ val. Bottom rows: stratum
statistics and YOLOX-m AP$_{50}$. Hybrid-SORT uses the \um-finetuned
OSNet-IBN-x1.0, as in \cref{tab:trackers_classagnostic}.}
\label{tab:supp_cond}
\setlength{\tabcolsep}{2.0pt}
\begin{tabular}{lrrrrrrrrr}
\toprule
 & \multicolumn{3}{c}{DAY ($n{=}78$)} & \multicolumn{3}{c}{NIGHT ($n{=}35$)} & \multicolumn{3}{c}{RAIN ($n{=}21$)} \\
\cmidrule(lr){2-4}\cmidrule(lr){5-7}\cmidrule(lr){8-10}
Tracker & HOTA & AssA & IDSW & HOTA & AssA & IDSW & HOTA & AssA & IDSW \\
\midrule
ByteTrack   & 51.6 & 68.9 & 1236 & 52.4 & 68.2 & 152 & 59.5 & 72.4 & 92 \\
OC-SORT     & 50.1 & 68.2 & 1547 & 51.3 & 66.8 & 216 & 59.6 & 71.8 & 163 \\
BoT-SORT    & 50.8 & 69.1 & 1308 & 52.0 & 67.9 & 190 & 60.3 & 72.9 & 125 \\
DeepOC-SORT & 50.1 & 68.3 & 1583 & 51.4 & 67.0 & 213 & 59.6 & 71.6 & 165 \\
Hybrid-SORT & 50.2 & 68.1 & 818  & 49.4 & 62.0 & 170 & 59.2 & 70.7 & 117 \\
TrackTrack  & \textbf{52.6} & 71.3 & 789 & \textbf{52.8} & 70.3 & 73 & \textbf{61.1} & 74.9 & 34 \\
DeepSORT    & 47.0 & 62.9 & 2467 & 48.9 & 62.5 & 495 & 55.4 & 66.6 & 310 \\
StrongSORT  & 50.2 & 67.8 & 2238 & 51.3 & 66.5 & 339 & 59.3 & 71.3 & 252 \\
\midrule
Obj./frame  & \multicolumn{3}{c}{43.3} & \multicolumn{3}{c}{21.3} & \multicolumn{3}{c}{25.1} \\
Occluded    & \multicolumn{3}{c}{45.3\%} & \multicolumn{3}{c}{35.5\%} & \multicolumn{3}{c}{37.7\%} \\
AP$_{50}$   & \multicolumn{3}{c}{41.9} & \multicolumn{3}{c}{43.6} & \multicolumn{3}{c}{56.5} \\
\bottomrule
\end{tabular}
\end{table}

\section{Results by Congestion}
\label{sec:supp_congestion}

Clips carry a congestion label assigned at selection time (low / medium /
high). \Cref{tab:supp_cong} shows that detection becomes harder as
congestion rises (AP$_{50}$ $50.8\to42.7\to40.7$), as expected.
Tracking HOTA, by contrast, \emph{increases} with congestion for every
tracker. The low-congestion stratum has the lowest DetA (28.3--32.4)
despite the highest AP$_{50}$. The two measure different things:
AP$_{50}$ integrates over all score thresholds, whereas DetA scores only the
boxes a tracker actually emits at its operating point. Averaged over the
eight trackers, emitted-box recall (DetRe) is markedly lower at low
congestion (36.4 vs.\ 45.9 and 49.5 for medium and high), and precision
(DetPr) is also lower than at medium congestion (54.9 vs.\ 68.3). Fixed
score and track-confirmation thresholds tuned for dense scenes therefore
transfer poorly to sparse ones. The low stratum is
small (13 clips, 9 from two sites), so this trend should be read with care.
TrackTrack leads in every stratum, but its margin over ByteTrack is
small ($+0.2$, $+1.1$, and $+0.9$ HOTA).

\begin{table}[H]\centering\scriptsize
\caption{Results by congestion on \um\ val.}
\label{tab:supp_cong}
\setlength{\tabcolsep}{2.0pt}
\begin{tabular}{lrrrrrrrrr}
\toprule
 & \multicolumn{3}{c}{Low ($n{=}13$)} & \multicolumn{3}{c}{Medium ($n{=}71$)} & \multicolumn{3}{c}{High ($n{=}50$)} \\
\cmidrule(lr){2-4}\cmidrule(lr){5-7}\cmidrule(lr){8-10}
Tracker & HOTA & DetA & IDSW & HOTA & DetA & IDSW & HOTA & DetA & IDSW \\
\midrule
ByteTrack   & 44.0 & 32.4 & 158 & 52.2 & 41.3 & 773  & 54.4 & 41.9 & 549 \\
OC-SORT     & 40.6 & 28.3 & 184 & 50.9 & 39.6 & 990  & 53.5 & 41.0 & 752 \\
BoT-SORT    & 41.7 & 29.5 & 154 & 51.7 & 40.3 & 836  & 54.0 & 41.4 & 633 \\
DeepOC-SORT & 40.5 & 28.3 & 191 & 50.8 & 39.6 & 1011 & 53.5 & 41.0 & 759 \\
Hybrid-SORT & 41.3 & 28.9 & 73  & 50.6 & 39.8 & 564  & 53.0 & 41.1 & 468 \\
TrackTrack  & \textbf{44.2} & 32.1 & 107 & \textbf{53.3} & 41.4 & 472 & \textbf{55.3} & 42.2 & 317 \\
DeepSORT    & 39.5 & 29.0 & 237 & 48.3 & 38.6 & 1715 & 49.6 & 38.2 & 1320 \\
StrongSORT  & 40.8 & 29.2 & 245 & 50.9 & 40.0 & 1410 & 53.5 & 41.1 & 1174 \\
\midrule
Obj./frame  & \multicolumn{3}{c}{16.2} & \multicolumn{3}{c}{33.1} & \multicolumn{3}{c}{41.1} \\
Occluded    & \multicolumn{3}{c}{24.1\%} & \multicolumn{3}{c}{43.0\%} & \multicolumn{3}{c}{44.6\%} \\
AP$_{50}$   & \multicolumn{3}{c}{50.8} & \multicolumn{3}{c}{42.7} & \multicolumn{3}{c}{40.7} \\
\bottomrule
\end{tabular}
\end{table}

\section{Per-Class Results}
\label{sec:supp_class}

\Cref{tab:supp_class} evaluates each tracker separately on motorcycles,
cars, and buses. \textbf{Among vehicles, motorcycles are the hardest class by a wide
margin}: HOTA is 45.8--49.6, versus 58.8--62.3 for cars and 66.9--69.9 for
buses. The gap appears in both detection and association (\eg, ByteTrack
DetA 38.9 vs.\ 48.9 and AssA 62.6 vs.\ 77.7 for motorcycles vs.\ cars).
Because motorcycles make up 58.7\% of all boxes and 5{,}573 of the
validation tracks, they dominate the class-agnostic scores in \cref{tab:trackers_classagnostic}. TrackTrack ranks first on all three classes.
\Cref{tab:supp_class2} reports the remaining classes. Pedestrians are the
hardest class (HOTA 29.2--36.7), mainly due to detection (DetA
17--23), followed by the pooled rare classes (37.9--41.2); trucks
(45.7--50.4) are comparable to motorcycles. TrackTrack again ranks first on every class.

\begin{table}[H]\centering\scriptsize
\caption{Per-class tracking on \um\ val. $n$: ground-truth tracks.
Each tracker is run on detections of that class only.
Hybrid-SORT uses the \um-finetuned OSNet-IBN-x1.0.}
\label{tab:supp_class}
\setlength{\tabcolsep}{3pt}
\begin{tabular}{lrrrrrrrrrrrr}
\toprule
 & \multicolumn{4}{c}{Motorcycle ($n{=}5{,}573$)} & \multicolumn{4}{c}{Car ($n{=}1{,}960$)} & \multicolumn{4}{c}{Bus ($n{=}96$)} \\
\cmidrule(lr){2-5}\cmidrule(lr){6-9}\cmidrule(lr){10-13}
Tracker & HOTA & DetA & AssA & IDSW & HOTA & DetA & AssA & IDSW & HOTA & DetA & AssA & IDSW \\
\midrule
ByteTrack   & 49.0 & 38.9 & 62.6 & 1196 & 61.1 & 48.9 & 77.7 & 146 & 68.8 & 58.0 & 83.3 & 9 \\
OC-SORT     & 47.5 & 37.1 & 61.5 & 1410 & 61.1 & 48.7 & 77.8 & 196 & 67.6 & 56.0 & 83.1 & 9 \\
BoT-SORT    & 48.2 & 37.7 & 62.4 & 1270 & 61.4 & 49.0 & 78.3 & 171 & 68.3 & 57.0 & 83.4 & 8 \\
DeepOC-SORT & 47.5 & 37.1 & 61.6 & 1421 & 61.1 & 48.7 & 77.9 & 198 & 67.6 & 56.0 & 83.0 & 10 \\
Hybrid-SORT & 46.9 & 37.4 & 59.6 & 750  & 60.9 & 48.8 & 77.3 & 126 & 67.7 & 56.1 & 83.2 & 5 \\
TrackTrack  & \textbf{49.6} & 38.6 & 64.6 & 752 & \textbf{62.3} & 49.3 & 80.0 & 48 & \textbf{69.9} & 58.9 & 84.8 & 0 \\
DeepSORT    & 45.8 & 37.0 & 57.5 & 2259 & 58.8 & 47.5 & 74.1 & 397 & 66.9 & 55.8 & 81.5 & 4 \\
StrongSORT  & 47.5 & 37.5 & 61.1 & 2083 & 60.7 & 48.6 & 77.0 & 365 & 67.5 & 56.4 & 82.4 & 18 \\
\bottomrule
\end{tabular}
\end{table}

\begin{table}[H]\centering\scriptsize
\caption{Per-class tracking for person, truck, and pooled rare classes
(bicycle, triwheeler, other, trailer) on \um\ val. $n$: ground-truth tracks.
Each tracker is run on detections of that class only.}
\label{tab:supp_class2}
\setlength{\tabcolsep}{3pt}
\begin{tabular}{lrrrrrrrrrrrr}
\toprule
 & \multicolumn{4}{c}{Person ($n{=}348$)} & \multicolumn{4}{c}{Truck ($n{=}165$)} & \multicolumn{4}{c}{Rare pooled ($n{=}110$)} \\
\cmidrule(lr){2-5}\cmidrule(lr){6-9}\cmidrule(lr){10-13}
Tracker & HOTA & DetA & AssA & IDSW & HOTA & DetA & AssA & IDSW & HOTA & DetA & AssA & IDSW \\
\midrule
ByteTrack   & 33.5 & 21.6 & 54.3 & 71  & 47.7 & 32.5 & 70.6 & 9  & 40.6 & 23.7 & 70.4 & 3 \\
OC-SORT     & 29.4 & 17.4 & 51.7 & 92  & 46.3 & 30.7 & 70.2 & 14 & 37.9 & 20.6 & 70.6 & 4 \\
BoT-SORT    & 30.4 & 18.6 & 51.8 & 91  & 47.3 & 31.6 & 71.2 & 11 & 38.9 & 21.7 & 70.6 & 4 \\
DeepOC-SORT & 29.2 & 17.4 & 51.3 & 105 & 46.3 & 30.7 & 70.2 & 12 & 37.9 & 20.6 & 70.6 & 6 \\
Hybrid-SORT & 29.3 & 17.5 & 51.3 & 93  & 45.9 & 30.7 & 68.9 & 10 & 37.9 & 20.6 & 70.6 & 3 \\
TrackTrack  & \textbf{36.7} & 22.9 & 61.2 & 48 & \textbf{50.4} & 34.3 & 74.3 & 0 & \textbf{41.2} & 24.1 & 71.3 & 0 \\
DeepSORT    & 30.3 & 19.3 & 48.7 & 100 & 45.7 & 31.0 & 67.8 & 23 & 38.6 & 21.9 & 69.0 & 4 \\
StrongSORT  & 30.5 & 18.7 & 52.1 & 152 & 46.2 & 31.1 & 69.1 & 34 & 38.2 & 21.5 & 68.8 & 11 \\
\bottomrule
\end{tabular}
\end{table}

\section{Qualitative Examples}
\label{sec:supp_qual}

\begin{figure}[H]\centering
\includegraphics[width=0.32\linewidth]{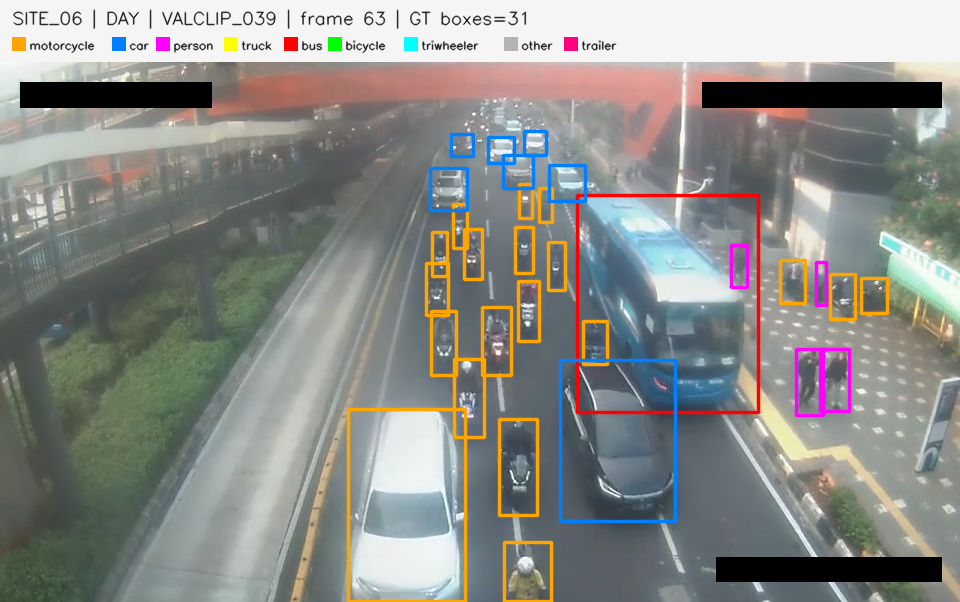}\hfill
\includegraphics[width=0.32\linewidth]{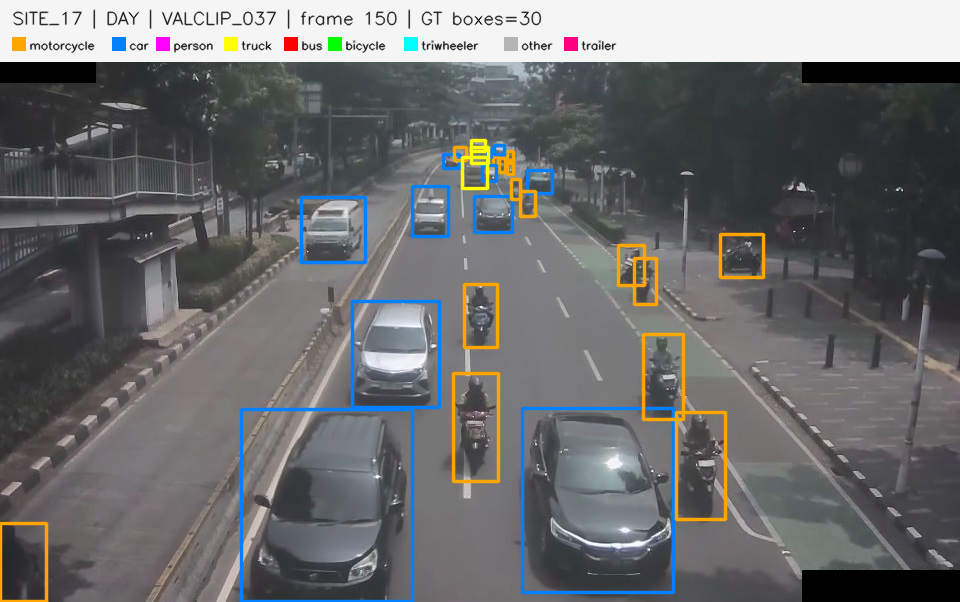}\hfill
\includegraphics[width=0.32\linewidth]{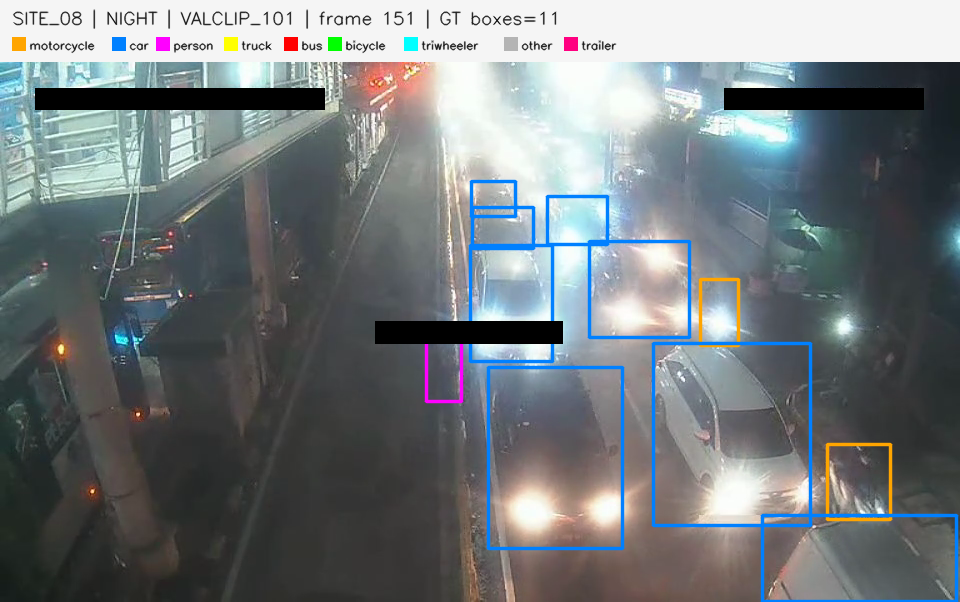}\\[3pt]
\includegraphics[width=0.32\linewidth]{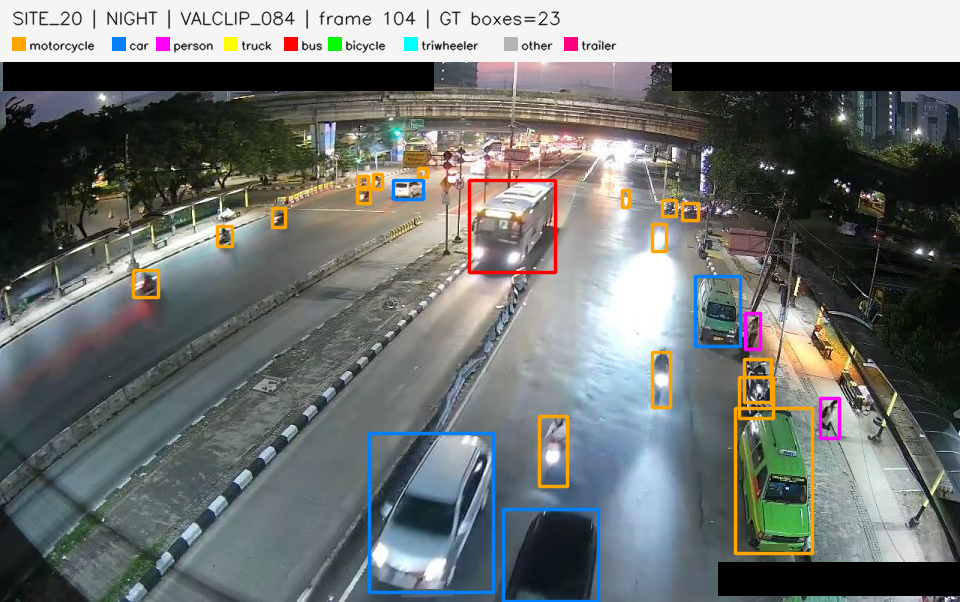}\hfill
\includegraphics[width=0.32\linewidth]{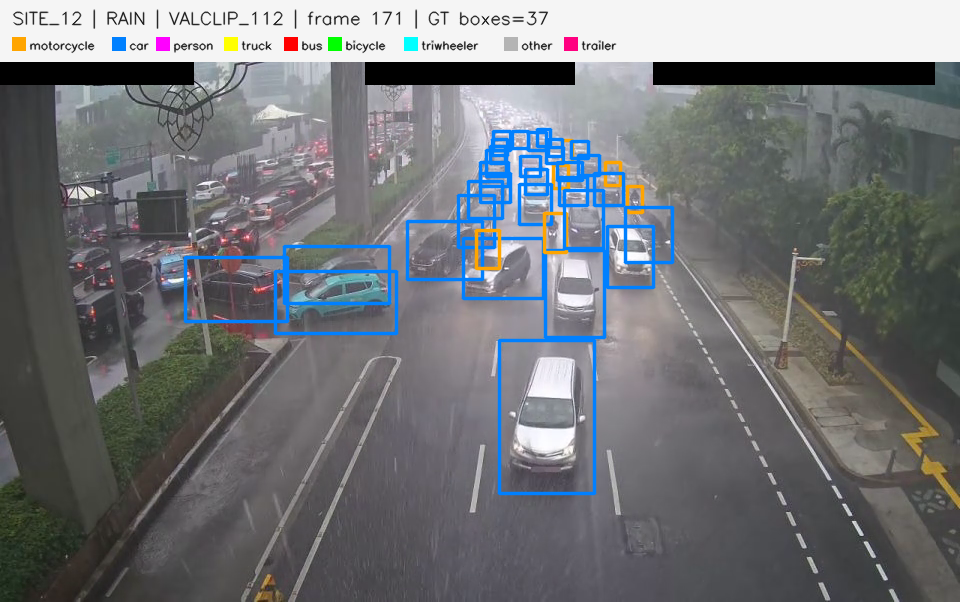}\hfill
\includegraphics[width=0.32\linewidth]{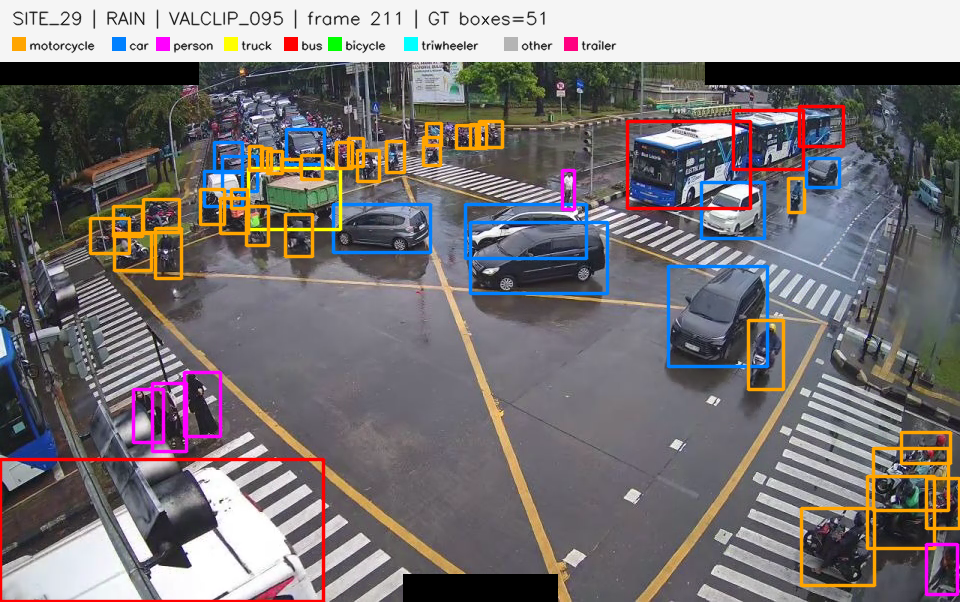}
\caption{One frame from each of the six validation sites (two day, two
night, two rain), with ground-truth boxes colored by class.}
\label{fig:supp_sites}
\end{figure}

\begin{figure}[H]\centering
\includegraphics[width=\linewidth]{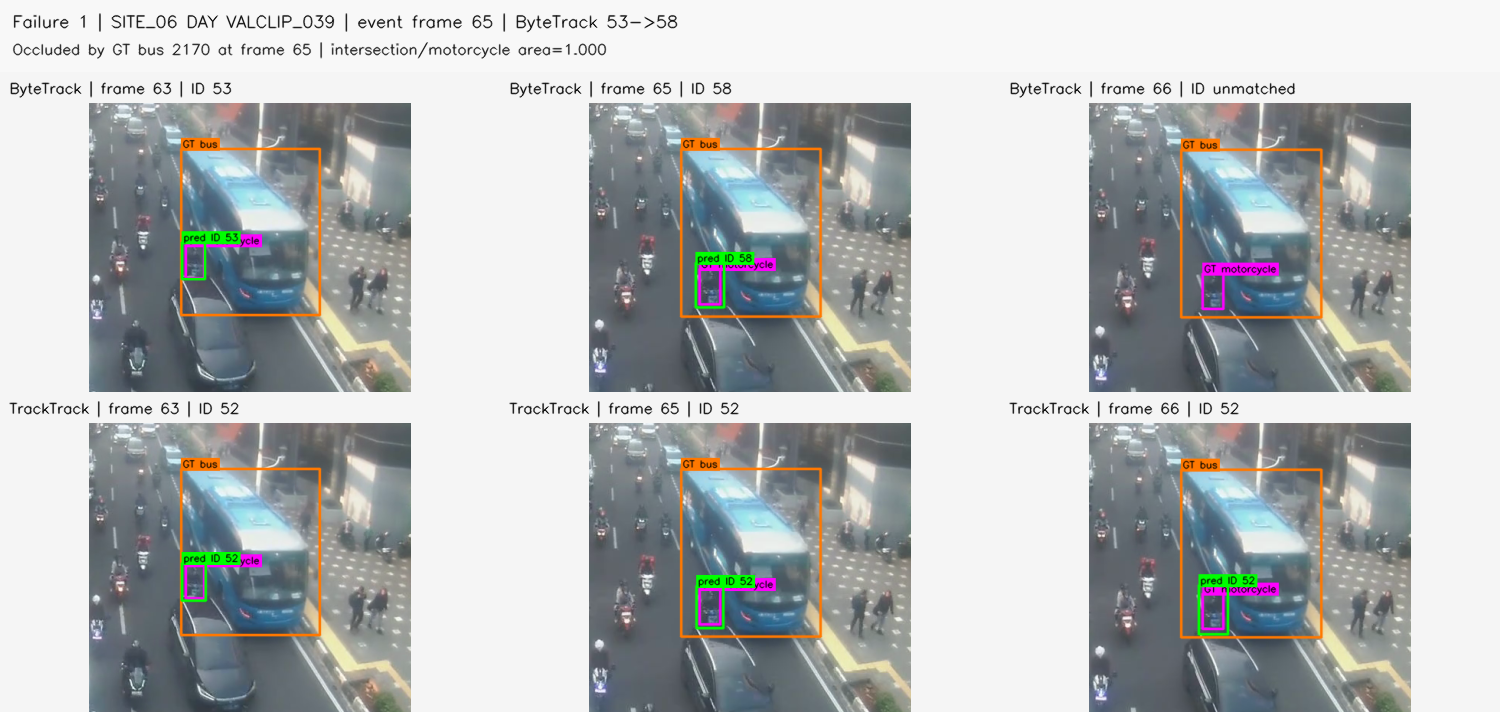}
\caption{Identity switch under occlusion. Top: ByteTrack changes the
motorcycle's identity (53$\to$58) as it passes behind a bus and then loses
it. Bottom: TrackTrack keeps identity 52 throughout. Further examples
(\texttt{failure\_02}, \texttt{failure\_03}) are provided as files.}
\label{fig:supp_fail}
\end{figure}

\Cref{fig:supp_sites} shows one annotated frame from each validation site
across day, night, and rain. \Cref{fig:supp_fail} shows a typical failure:
a motorcycle passing behind a bus. ByteTrack switches the identity as the
occlusion begins and then loses the target, whereas TrackTrack keeps one
identity. Over the validation set, 270 such events meet our strict rule
(ByteTrack identity change within five frames while the ground-truth
motorcycle is flagged \texttt{occluded} and overlapped by a car, truck, or
bus at least 1.5$\times$ its area). All frames are taken from the
anonymized release; on-screen CCTV text overlays (site names, agency labels,
timestamps) are masked.

\section{License}
\label{sec:supp_license}

The anonymized clips, annotations, and code will be released  under the Creative Commons
Attribution 4.0 International license (CC BY 4.0). Unredacted footage is
not distributed. The release includes responsible-use guidance prohibiting
attempts to identify or re-identify individuals or vehicles, and a channel
through which removal requests are processed within 30
days.

\bibliographystyle{ieeenat_fullname}
\bibliography{references}

\end{document}